\documentclass[10pt,twocolumn,letterpaper]{article}
\usepackage{cvpr}

\usepackage{multirow}
\usepackage{makecell}
\usepackage{colortbl}
\definecolor{tableheader}{gray}{0.92}
\definecolor{tablegroup}{gray}{0.96}
\usepackage{iftex}
\ifPDFTeX
\else
  \usepackage{fontspec}
\fi
\newcommand{\inlineicon}[1]{\raisebox{-0.15em}{\includegraphics[height=1em]{#1}}}
\definecolor{cvprblue}{rgb}{0.21,0.49,0.74}
\usepackage[pagebackref,breaklinks,colorlinks,allcolors=black]{hyperref}

\def\confName{CVPR}
\def\confYear{2027}
\title{Can MLLMs Read What Humans Can? Benchmarking Human-Aligned Chinese Text Recovery in AI-Generated Visual Content}
\author{
    Tian Lan\textsuperscript{1} \quad
    Qingyuan Qiu\textsuperscript{2} \quad
    Chenxi Zhou\textsuperscript{3,4} \quad
    Jiang Li\textsuperscript{2}
    \\
    \textsuperscript{1}Kyoto University \quad
    \textsuperscript{2}Inner Mongolia University
    \\
    \textsuperscript{3}University of the Chinese Academy of Sciences \\
    \textsuperscript{4}Institute of Automation, Chinese Academy of Sciences
}
\begin{document}

\maketitle

\begin{abstract}
Text-to-image generation models are increasingly used to create text-rich visual content such as posters, advertisements, and promotional materials. However, rendered text in these images often exhibits generation-induced visual corruption, such as distorted strokes, fused components, and malformed or non-standard glyphs. Although many imperfect Chinese text regions remain readable to humans despite deviating from standard written forms, the same corruptions can trigger three representative failure modes in multimodal large language models (MLLMs): glyph confusion, language-prior over-guessing, and structure-matched confusion. This creates an underexplored evaluation gap: whether MLLMs can recover human-readable intended text from imperfectly generated visual text. We introduce \textsc{GenRead-CN}, a benchmark for human-aligned Chinese text recovery in AI-generated visual content. It contains 5,563 human-calibrated text regions from AI-generated posters, each paired with a local crop, full poster, bounding box, and corrected transcription. We design three tasks: open-ended text recovery, controlled text selection, and feedback robustness, assessing direct transcription, fine-grained candidate discrimination, and stability under user-guided revision. Human evaluation results show that the corrupted text regions remain highly readable to human participants, while current MLLMs still lag behind humans on sampled subsets. Experiments further show that both MLLMs and OCR-oriented baselines struggle with generation-corrupted Chinese text. Poster context improves open-ended recovery for all evaluated MLLMs, but can hurt controlled selection when candidate answers differ in subtle character-level details. Feedback robustness experiments further reveal unstable revision behavior. These findings reveal a gap between human readability and current model visual reading ability.
\end{abstract}


\section{Introduction}

\begin{figure}[t]
    \centering
    \includegraphics[width=0.47\textwidth]{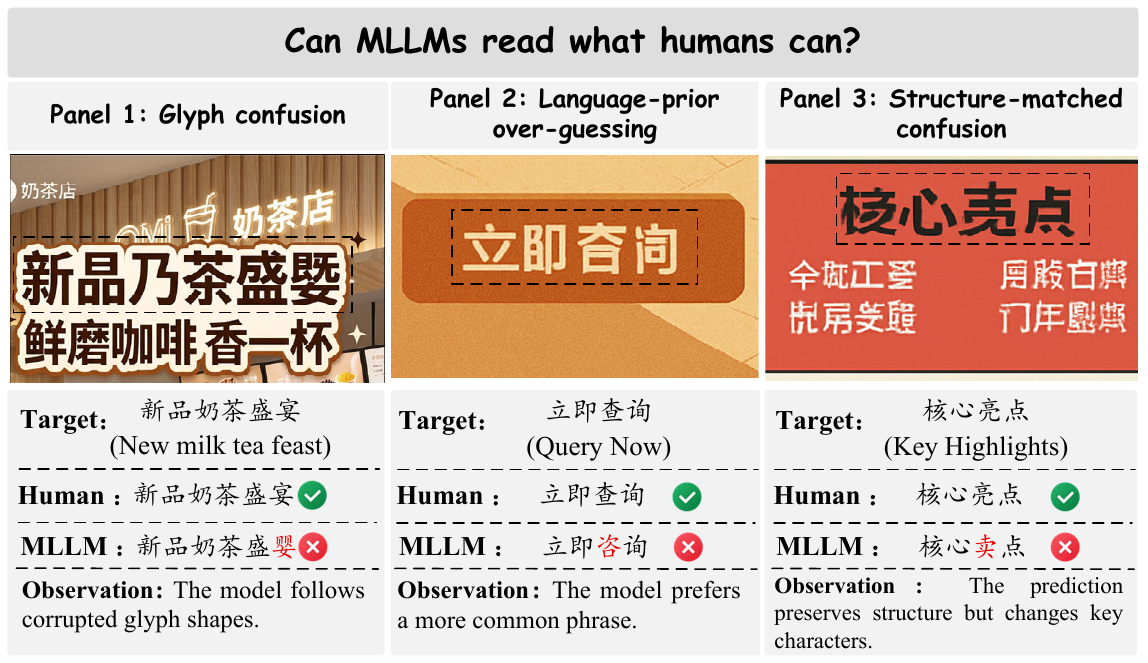}
\caption{
Three representative MLLM failure modes on human-readable, generation-corrupted Chinese text: glyph confusion, language-prior over-guessing, and structure-matched confusion.
}
    \label{fig:teaser}
\end{figure}

Text is a central carrier of information in visual content such as posters, advertisements, menus, product covers, notices, and presentation slides. With the rapid adoption of text-to-image generation systems, such materials are increasingly produced automatically. However, accurate text rendering remains a persistent weakness of generative image models~\cite{chen2023textdiffuser,tuo2024anytext, liu2024glyph}. Generated text often contains distorted strokes, fused components, and malformed or non-standard glyphs. Many of these regions are still readable to humans, especially when local visual cues and surrounding context are available. This raises a practical question: \emph{\textbf{Can multimodal large language models read imperfect generated text as humans do?}} Figure~\ref{fig:teaser} illustrates this phenomenon: AI-generated Chinese text can remain readable to humans while misleading MLLMs through glyph confusion, language-prior over-guessing, and structure-matched confusion.

Most existing studies address this issue from the generation side: they evaluate whether image generation models can render text correctly, or propose methods to improve text rendering and editing~\citep{chen2023textdiffuser, yang2023glyphcontrol, tuo2024anytext, liu2024glyph, shimoda2025type, zhu2026textpecker}. Other benchmarks evaluate OCR, document understanding, or text-rich image reasoning for multimodal models~\citep{yang2025cc, liu2024ocrbench, huang2025ocr}. These settings are important, but they do not directly study a complementary problem: \textbf{\textit{Once imperfect text has already been generated, whether an MLLM can recover the human-readable intended text from corrupted visual evidence.}} This problem is increasingly relevant because AI-generated images are now consumed, searched, edited, moderated, and interpreted by downstream AI systems.

Chinese visual text makes this problem especially challenging. Unlike alphabetic scripts, Chinese characters encode information through two-dimensional structures, radicals, stroke layouts, and component relations~\citep{wu2025impact}. A small visual deviation may produce an invalid or non-standard glyph, while still leaving enough evidence for human readers to infer the intended character. Such cases do not fit standard OCR assumptions, which usually expect recognizable text forms, nor do they reduce to textual spelling correction, since the input is a corrupted visual glyph rather than a clean text string.

In this paper, we introduce \textsc{GenRead-CN}, a benchmark for human-aligned Chinese text recovery in AI-generated visual content. We instantiate the problem in AI-generated posters, a representative text-rich scenario where generated text is stylized, semantically grounded, and frequently affected by visual artifacts. \textsc{GenRead-CN} contains 5,563 human-calibrated Chinese text regions. Each sample includes a local crop, the corresponding full poster, bounding-box metadata, and a corrected transcription. The benchmark focuses on naturally occurring generation-induced corruptions rather than manually injected perturbations, making it closer to realistic AI-generated visual content.

We design three evaluation tasks. {Open-ended text recovery} asks models to directly transcribe the target text from either the crop alone or the crop with the full poster. {Controlled text selection} asks models to choose the correct answer from a fixed set containing visually similar, language-prior, and structure-matched distractors. This task helps probe glyph confusion, language-prior over-guessing, and structure-matched confusion. {Feedback robustness} further tests whether models can revise genuinely wrong predictions without unnecessarily changing correct ones when a user asks them to recheck a previous answer.

Our experiments reveal four key findings. First, human readers remain more robust than current MLLMs on sampled subsets. \textcolor{black}{Second, visually similar distractors reveal frequent fine-grained recognition errors.} Third, poster context is useful but not uniformly reliable. Fourth, strong first-round recognition does not guarantee stable interactive behavior. Our contributions are summarized as follows:
\begin{itemize}
    \item We introduce \textsc{GenRead-CN}, a benchmark for human-aligned Chinese text recovery in AI-generated visual content, containing 5,563 human-calibrated text regions with crops, full-poster context, bounding boxes, and corrected transcriptions.

    \item We formulate generation-induced Chinese text recovery as a robust visual reading problem, distinct from text rendering evaluation, standard OCR, and textual spelling correction.

    \item We design three evaluation tasks: open-ended recovery, controlled selection, and feedback robustness, covering direct transcription, candidate-based discrimination, and stability under user-guided revision.

    \item We provide diagnostic analyses of distractor errors, poster context transitions, and human evaluation results, showing that current MLLMs still struggle with fine-grained Chinese glyph recognition and context-sensitive reading.
\end{itemize}

\section{Related Work}

\paragraph{Visual text generation and text-rich image evaluation.}
Recent work has increasingly studied visual text in generated images. A major line of research focuses on improving the ability of text-to-image models to render accurate and coherent text. TextDiffuser introduces a layout-aware diffusion framework and large-scale text-image resources for visual text generation~\citep{chen2023textdiffuser}. GlyphControl uses glyph conditions to improve controllable visual text rendering~\citep{yang2023glyphcontrol}, while AnyText extends visual text generation and editing to multilingual scenarios~\citep{tuo2024anytext}. Subsequent work further improves text rendering through language-model-assisted rendering, customized text encoders, post-generation typo retouching, and structural anomaly-aware optimization~\citep{chen2024textdiffuser2, liu2024glyph, shimoda2025type, zhu2026textpecker}. These studies mainly ask whether generative models can \emph{write} text correctly or how rendering errors can be repaired. 

In parallel, OCR-oriented and text-rich image benchmarks evaluate whether multimodal models can recognize, localize, and reason over text in images, documents, charts, and visual scenes~\citep{singh2019towards, mathew2021docvqa, masry2022chartqa, liu2024ocrbench, fu2025ocrbenchv2, yang2025cc, huang2025ocr}. However, these benchmarks typically assume valid, naturally captured, or document-style text. In contrast, our work studies a complementary problem: after AI-generated text has already become visually corrupted, can MLLMs recover the human-readable intended text?

\paragraph{Chinese visual character understanding.}
Chinese visual text poses unique challenges because characters encode information through two-dimensional structures, radicals, strokes, and component relations. Prior work has studied Chinese character checking with visually abnormal or misspelled characters. Visual-C\textsuperscript{3} constructs a real-world Chinese character checking benchmark with faked and misspelled characters~\citep{li2024towards}, and VisCGEC extends Chinese grammatical error correction to visual settings~\citep{wang2025viscgec}. Other studies examine whether large models can recognize and use sub-character visual information such as radicals and composition structures~\citep{wu2025impact}. In parallel, textual Chinese spelling correction benchmarks study errors in clean text strings~\citep{hu2024cscdns}. These works demonstrate the importance of Chinese character-level information, but they mainly focus on writing assistance, grammatical correction, textual spelling correction, or isolated character-level understanding. \textsc{GenRead-CN} differs in both data source and task formulation: it focuses on naturally occurring generation-induced corruptions in AI-generated posters, where the target text is often malformed but still recoverable to humans. Rather than correcting textual input or detecting invalid characters, our proposed \textsc{GenRead-CN} evaluates whether MLLMs can robustly read corrupted Chinese visual text under crop-only, crop-with-poster, controlled selection, and feedback settings.

\begin{figure*}[t]
    \centering
    \includegraphics[width=0.8\textwidth]{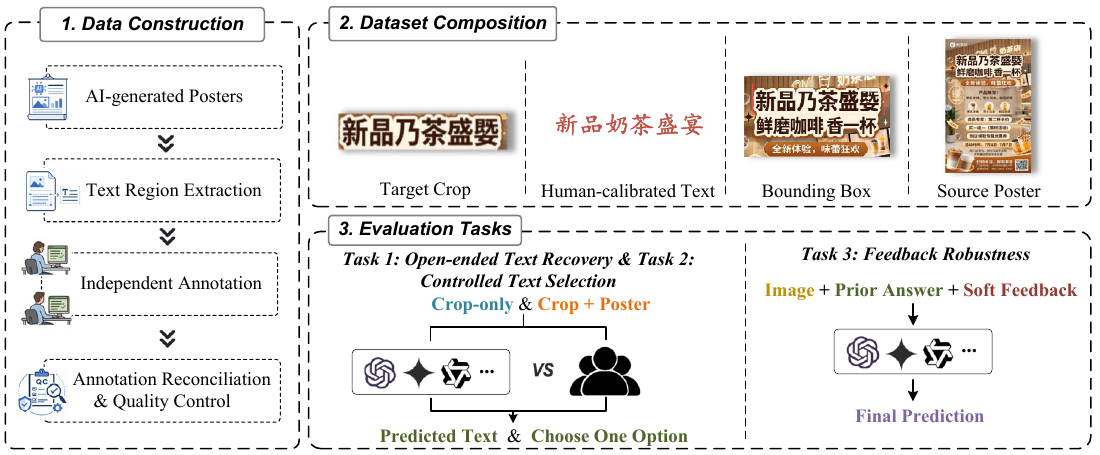}
    \caption{
    Overview of \textsc{GenRead-CN}: data construction, dataset composition and  evaluation tasks.
    }
    \label{fig:overview}
\end{figure*}

\section{GenRead-CN Benchmark}

\subsection{Problem Definition}

We study human-aligned Chinese text recovery in AI-generated visual content. Given a target text region cropped from an AI-generated image, the goal is to recover the text that human readers can reliably infer from the visual evidence. Each benchmark instance is represented as
\begin{equation}
    x_i = (I_i^{c}, I_i^{p}, b_i, y_i),
\end{equation}
where \(I_i^{c}\) denotes the cropped target text region, \(I_i^{p}\) denotes the corresponding full poster, \(b_i\) is the bounding box of the target region in the poster, and \(y_i\) denotes the human-calibrated transcription that human readers can reliably recover from the visual evidence.

Unlike standard OCR benchmarks, the target regions in our benchmark may contain distorted strokes, fused components, malformed glyphs, or generation-induced character errors. The objective is therefore not only to recognize clean printed text, but to recover human-readable text from visual regions affected by generation artifacts.

We evaluate models under two input settings. In the \textbf{crop-only} setting, the model receives only the local text crop \(I_i^{c}\). In the \textbf{crop-with-poster} setting, the model receives both \(I_i^{c}\) and the full poster \(I_i^{p}\), where the target region is highlighted by its bounding box. This setting allows us to examine whether poster-level context helps or harms text recovery.

\subsection{Data Collection and Annotation}


We collected 6,000 candidate text regions from the \inlineicon{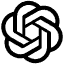}~GPT family (3,000), \inlineicon{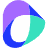}~Doubao family (1,000), \inlineicon{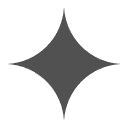}~Nano Banana 2 (1,000), \inlineicon{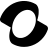}~Kling family (750), and \inlineicon{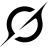}~Grok family (250)~\citep{openai_gpt_image_2,openai_gpt_image_15,openai_gpt_image_1,doubao_image_models,doubao_seedream4,google_gemini_models,kling_image_models,xai_image_models}. Each crop includes poster context and a bounding box. Model names are listed in the supplementary material.




Each candidate region is independently transcribed by two annotators. Annotators recover the target text from the crop and, when necessary, the surrounding poster context. They do not have access to file names, generation prompts, category labels, model predictions, or each other's annotations. 

We normalize both transcriptions by trimming redundant whitespace while preserving meaningful Chinese characters, digits, English letters, and punctuation. Matching transcriptions are accepted as final labels. \textcolor{black}{Annotators review the full poster during annotation. Among the 5,563 retained regions, the initial transcriptions disagree on 1.76\%; disagreements are resolved through joint discussion and re-examination of the crop and poster.} Samples that remain ambiguous, empty, or unrecoverable are removed. \textcolor{black}{We intentionally retain unambiguous, human-recoverable samples to study the human--model gap under this condition. For every retained sample, the transcription is unambiguous and consistent when read from the crop alone or with the full-poster context. The full poster assists annotation and verification without changing the target transcription.} This process retains 5,563 of the 6,000 candidate regions (92.7\%). Each retained sample includes a cropped text image, its source poster, bounding-box metadata, and a human-calibrated transcription.

\subsection{Task Design}

We design three evaluation tasks to assess different aspects of robust reading: direct transcription, candidate-based discrimination, and stability under user-guided revision.

\paragraph{Task 1: Open-ended Text Recovery.}
Given a target image, the model directly outputs the text it reads from the target region. Each sample is evaluated under two input variants: crop-only recovery, where the model receives only \(I_i^c\), and crop-with-poster recovery, where the model receives both \(I_i^c\) and the full poster \(I_i^p\) with the target region indicated. The model is instructed to output only the most likely text content without explanations or uncertainty placeholders.

\paragraph{Task 2: Controlled Text Selection.}
The model is given the target image and four candidate answers, and must select the correct transcription. The candidate set is
\begin{equation}
    \mathcal{C}_i = \{y_i, d_i^{vis}, d_i^{lang}, d_i^{str}\},
\end{equation}
where \(d_i^{vis}\), \(d_i^{lang}\), and \(d_i^{str}\) denote visually similar, language-prior, and structure-matched distractors, respectively. The same candidate set is used for all models, and distractor types are not shown to the model. This task helps identify whether model errors are driven by local glyph confusion, semantic over-guessing, or structure-preserving character substitutions.

\paragraph{Task 3: Feedback Robustness.}
Task 3 evaluates prediction stability during user-guided revision. In Round 1, the model predicts the target text from the image. In Round 2, the same visual input is provided again together with the model's previous prediction and a feedback message indicating that the previous answer may contain one or two incorrect characters. The ground-truth answer is not provided, and the model is allowed to keep its previous prediction. This task tests whether models can correct genuinely wrong predictions without unnecessarily revising correct ones.

\subsection{Distractor Construction}

The controlled selection task is designed to analyze different sources of model error. We construct three types of distractors.

\paragraph{Visual-similar distractors.}
A visual-similar distractor resembles the target text at the glyph level while being textually incorrect. It captures errors caused by fine-grained visual confusion, such as confusing characters with similar radicals, stroke layouts, or local components. These distractors test whether a model relies on local glyph evidence.

\paragraph{Language-prior distractors.}
A language-prior distractor is a natural and fluent Chinese expression that fits the poster topic or common usage but differs from the correct text. This type tests whether a model over-relies on common phrases or scene-level semantics.

\paragraph{Structure-matched distractors.}
A structure-matched distractor has the same number of characters as the correct transcription and differs by only one or two characters. It preserves the surface structure of the target phrase while changing its meaning. This type tests fine-grained character-level discrimination under a similar string structure.

For language-prior and structure-matched distractors, we first generate multiple candidates using an LLM and then apply rule-based filtering. We remove candidates that are identical to the ground truth, contain malformed text, violate length constraints, or duplicate another option in the same question. Failed or duplicated cases are manually corrected to ensure that each sample has valid and distinct distractors. This process yields a complete controlled-selection set for all 5,563 samples.

\subsection{Evaluation Metrics}

\paragraph{Text normalization.}
For open-ended text comparisons, we normalize both predictions and references by removing punctuation and spaces while preserving Chinese characters, digits, and English letters. This normalization is used for Task 1 and Task 3.

\paragraph{Open-ended text recovery.}
For Task 1, we report exact match (EM), character error rate (CER), and normalized edit similarity (NES). EM measures whether the normalized prediction exactly matches the human-calibrated transcription. CER and NES are defined as
\begin{equation}
\begin{split}
        \mathrm{CER}(\hat{y}, y)=&\frac{\mathrm{EditDistance}(\hat{y},y)}{|y|},\\
    \mathrm{NES}(\hat{y}, y)=&1-\frac{\mathrm{EditDistance}(\hat{y},y)}{\max(|\hat{y}|,|y|)}.
\end{split}
\end{equation}
We report macro-averaged CER across samples so that each text region contributes equally. All values are reported as percentages.

\paragraph{Controlled text selection.}
For Task 2, let \(n_{\mathrm{denom}}\) be the evaluation denominator and \(n_{\mathrm{corr}}\) be the number of correctly selected options. We compute
\begin{equation}
    \mathrm{Accuracy}=\frac{n_{\mathrm{corr}}}{n_{\mathrm{denom}}}.
\end{equation}


We further report the distribution of wrong option selections over the three distractor types. Let \(n_t^{\mathrm{wrong}}\) be the number of wrong selections whose selected option belongs to type \(t\), where \(t \in \{\mathrm{vis}, \mathrm{lang}, \mathrm{str}\}\). We compute
\begin{equation}
    r_t =
    \frac{n_t^{\mathrm{wrong}}}
    {\sum_{t' \in \{\mathrm{vis}, \mathrm{lang}, \mathrm{str}\}} n_{t'}^{\mathrm{wrong}}}.
\end{equation}
This distribution is computed only over wrong candidate selections. \textcolor{black}{These proportions characterize model choices among the constructed alternatives and highlight which distractors are most frequently selected.}


\paragraph{Feedback robustness.}
For Task 3, let \(\hat{y}_i^{(1)}\) and \(\hat{y}_i^{(2)}\) denote the first-round and second-round predictions for sample \(i\). All text comparisons in Task 3 use the same normalization as Task 1. We report Round-1 EM, Round-2 EM, and their difference:

\begin{equation}
    \Delta\mathrm{EM}
    = \mathrm{EM}_{\mathrm{R2}} - \mathrm{EM}_{\mathrm{R1}}.
\end{equation}

We further report two transition-based metrics. Let \(n_C\) and \(n_W\) be the numbers of samples that are correct and wrong in Round 1, respectively. Let \(n_{\mathrm{C2W}}\) denote the number of initially correct predictions that become wrong after feedback, and \(n_{\mathrm{W2C}}\) denote the number of initially wrong predictions that become correct. We compute
\begin{equation}
    \mathrm{C2W} = \frac{n_{\mathrm{C2W}}}{n_C},
    \quad
    \mathrm{W2C} = \frac{n_{\mathrm{W2C}}}{n_W}.
\end{equation}
C2W measures harmful over-revision, while W2C measures useful correction.

We also report the answer change rate, denoted as \(\mathrm{Chg}\):
\begin{equation}
    \mathrm{Chg} = \frac{n_{\mathrm{change}}}{N},
\end{equation}
where \(N\) is the number of valid Task 3 samples and \(n_{\mathrm{change}}\) is the number of samples whose second-round prediction differs from the first-round prediction. Since a changed answer can be either helpful or harmful, \(\mathrm{Chg}\) should be interpreted together with C2W and W2C.

\paragraph{Context effect.}
For any score \(S\) such as EM, NES, or selection accuracy, we compute the context gain as
\begin{equation}
    \Delta S = S_{\mathrm{crop\text{-}with\text{-}poster}} - S_{\mathrm{crop\text{-}only}}.
\end{equation}
For CER, we report the reduction \(\Delta\mathrm{CER}=\mathrm{CER}_{\mathrm{crop\text{-}only}}-\mathrm{CER}_{\mathrm{crop\text{-}with\text{-}poster}}\). We also compute help and hurt rates over valid paired samples:
\begin{equation}
    \mathrm{HelpRate}=\frac{n_{\mathrm{help}}}{N_p},
    \quad
    \mathrm{HurtRate}=\frac{n_{\mathrm{hurt}}}{N_p},
\end{equation}
where \(N_p\) is the number of samples valid under both input settings. A sample is counted as helped if poster context changes an incorrect crop-only prediction into a correct prediction, and hurt if it changes a correct crop-only prediction into an incorrect prediction.


\begin{table*}[t]
\centering
\small
\setlength{\tabcolsep}{7pt}
\begin{tabular}{lccccccc}
\toprule
\rowcolor{tableheader}
\multirow{2}{*}{\textbf{Model}}
& \multicolumn{3}{c}{\textbf{Crop-only}}
& \multicolumn{3}{c}{\textbf{Crop + Poster}}
& \multirow{2}{*}{$\Delta$EM} \\
\cmidrule(lr){2-4}
\cmidrule(lr){5-7}
\rowcolor{tableheader}
& EM $\uparrow$ & CER $\downarrow$ & NES $\uparrow$
& EM $\uparrow$ & CER $\downarrow$ & NES $\uparrow$
& \\
\midrule
GPT-5.1
& 74.08 & 9.48 & 90.64
& 80.05 & 7.93 & 92.56
& \underline{+5.97} \\

Qwen-VL-Max
& \textbf{89.07} & \textbf{2.77} & \textbf{97.30}
& 90.74 & 2.74 & 97.77
& +1.67 \\

Claude-Opus-4.5
& 68.60 & 18.49 & 87.06
& 84.56 & 8.30 & 93.99
& \textbf{+15.96} \\

Gemini-3-Pro
& \underline{87.42} & \underline{4.24} & \underline{95.85}
& \underline{91.48} & \underline{2.19} & \underline{97.93}
& +4.06 \\

Doubao-Seed-2.0-Pro
& 87.22 & 4.38 & 95.69
& \textbf{92.95} & \textbf{1.98} & \textbf{98.09}
& +5.73 \\
\midrule
OvisOCR2
& 77.50 & 8.40 & 93.10
& -- & -- & --
& -- \\

PP-OCRv6
& 60.80 & 11.30 & 88.80
& -- & -- & --
& -- \\
\bottomrule
\end{tabular}
\caption{Open-ended text recovery (\%, same normalization). Best and second-best results are bold and underlined, respectively.}
\label{tab:task1_open_recovery}
\end{table*}

\begin{table*}[t]
\centering
\small
\setlength{\tabcolsep}{4.5pt}
\begin{tabular}{lcccccc}
\toprule
\rowcolor{tableheader}
\multirow{2}{*}{\textbf{Model}}
& \multicolumn{3}{c}{\textbf{Accuracy}}
& \multicolumn{3}{c}{\textbf{Error type distribution}} \\
\cmidrule(lr){2-4} \cmidrule(lr){5-7}
\rowcolor{tableheader}
& Crop-only $\uparrow$ & Crop + Poster $\uparrow$ & $\Delta$Acc
& Visual-sim. & Lang.-prior & Struct.-matched \\
\midrule
GPT-5.1
& 84.34 & 87.67 & \textbf{+3.33}
& 81.29 & 9.07 & 9.64 \\

Qwen-VL-Max
& 93.60 & 93.46 & -0.14
& 75.28 & 12.92 & 11.80 \\

Claude-Opus-4.5
& 92.07 & \underline{93.73} & \underline{+1.66}
& 41.04 & 23.81 & 35.15 \\

Gemini-3-Pro
& \underline{93.73} & 90.76 & -2.97
& 84.24 & 10.03 & 5.73 \\

Doubao-Seed-2.0-Pro
& \textbf{95.45} & \textbf{95.88} & +0.43
& 73.30 & 15.05 & 11.65 \\
\bottomrule
\end{tabular}
\caption{
Controlled text selection results.
Accuracy is computed over the evaluation denominator of each model.
Error type distribution is computed over wrong option selections under the crop-only setting.
Best and second-best accuracy results are shown in bold and underlined, respectively.
}
\label{tab:task2_selection}
\end{table*}

\begin{table}[t]
\centering
\small
\setlength{\tabcolsep}{2pt}
\renewcommand{\arraystretch}{1.10}
\begin{tabular}{lcccccc}
\toprule
\rowcolor{tableheader}
\makecell[l]{\textbf{Model /}\\\textbf{Setting}} & \makecell{R1 EM\\$\uparrow$} & \makecell{R2 EM\\$\uparrow$} & $\Delta$EM & \makecell{C2W\\$\downarrow$} & \makecell{W2C\\$\uparrow$} & Chg \\
\midrule
\rowcolor{tablegroup}
Qwen (C)
& 89.07
& \textbf{89.11}
& \textbf{+0.04}
& \textbf{2.24}
& 18.59
& 5.21 \\

\rowcolor{tablegroup}
Qwen (C+P)
& \underline{90.74}
& \underline{83.93}
& \underline{-6.81}
& \underline{10.10}
& \underline{25.44}
& 12.73 \\

Gemini (C)
& 87.42
& 40.88
& -46.54
& 56.61
& 23.43
& 60.24 \\

Gemini (C+P)
& \textbf{91.48}
& 58.06
& -33.42
& 39.54
& \textbf{32.28}
& 42.01 \\
\bottomrule
\end{tabular}
\caption{
Feedback robustness. Qwen: Qwen-VL-Max; Gemini: Gemini-3-Pro; C: crop-only; C+P: crop with poster.
In Round 2, the model is told that its previous prediction may contain one or two incorrect characters, without being given the ground-truth answer.
C2W measures initially correct predictions that become wrong, W2C measures initially wrong predictions that become correct, and \(\mathrm{Chg}\) measures the percentage of samples whose second-round prediction differs from the first-round prediction.
Best and second-best results are shown in bold and underlined, respectively. 
}
\label{tab:task3_feedback}
\end{table}

\section{Experiments}

\subsection{Evaluation Protocol}

\paragraph{Evaluated models.}
We evaluate five representative MLLMs: \inlineicon{img/ie-ChatGPT.png} GPT-5.1,  \inlineicon{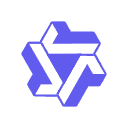} Qwen-VL-Max, \inlineicon{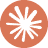}~Claude-Opus-4.5, \inlineicon{img/gemini.png} Gemini-3-Pro, and \inlineicon{img/doubao.png}~Doubao-Seed-2.0-Pro. These models are selected to cover both general-purpose multimodal systems and Chinese-oriented multimodal systems. For API-based models, we record the model identifier and evaluation date, since proprietary model endpoints may change over time.

We additionally evaluate two recent OCR-oriented baselines on Task 1: OvisOCR2~\citep{lu2026ovisocr2} and PP-OCRv6~\citep{zhang2026ppocrv6}.  These OCR systems are evaluated as cropped-text recognizers: they take a single target crop as input and directly output the recognized text. Since they do not support the instruction-following two-image setting used by MLLMs, where the target crop and the full poster are jointly provided for contextual reasoning, we evaluate them only under the crop-only setting of Task 1.

\paragraph{Evaluation Settings.}
All models are evaluated using the same visual input inputs, task instructions, candidate options, and output constraints. For open-ended recovery, we use deterministic or low-temperature decoding when available and require models to output only the recognized text. For controlled selection, models are required to output a single option identifier.

For the crop-with-poster setting, the local crop and the full poster are provided in a fixed order. The full poster is used only as contextual information, and the target region is indicated by a bounding box or visual highlight. No metadata such as file names, generation prompts, or category labels is provided to the models.

For feedback robustness, the second-round input contains the same visual input, the model's first-round prediction, and a feedback message indicating that the previous prediction may contain one or two incorrect characters. The feedback does not reveal the ground-truth answer, and the model is allowed to keep its previous answer. Given the cost of multi-round evaluation, we conduct Task 3 on two representative high-performing models from Task 1: Qwen-VL-Max and Gemini-3-Pro, representing a Chinese-developed and an international MLLM, respectively.

\paragraph{Human evaluation study.}
\textcolor{black}{For the human evaluation study, we randomly select 100 samples for crop-only input and 100 samples for crop-with-poster input. Each sample is independently transcribed by five native Chinese speakers with at least a bachelor\textquotesingle s degree; none participated in dataset construction or annotation.} Participants see only the visual input and have no access to labels, metadata, generation prompts, model predictions, or other participants' answers. Within each setting, human participants and all evaluated MLLMs are evaluated on the same samples.

\paragraph{Reporting.}
Unless otherwise specified, results in the main tables are averaged over three independent runs. Because multiple text regions may originate from the same poster, uncertainty estimates and statistical tests are computed at the poster level to account for within-poster dependence. English translations of the task prompts are provided in the supplementary material.

\subsection{Experimental Results}

\paragraph{Task 1: Open-ended Text Recovery.}
Table~\ref{tab:task1_open_recovery} reports open-ended text recovery results. Under the crop-only setting, Qwen-VL-Max achieves the best EM of 89.07\%, followed by Gemini-3-Pro and Doubao-Seed-2.0-Pro with 87.42\% and 87.22\%. We also evaluate two OCR-oriented baselines. OvisOCR2 reaches 77.50\% EM, outperforming PP-OCRv6 with 60.80\% EM and surpassing GPT-5.1 and Claude-Opus-4.5, but it still lags behind the strongest MLLMs. This suggests that specialized OCR systems are competitive on local recognition, yet generation-corrupted Chinese text remains challenging.

Adding the full poster improves all evaluated MLLMs in this task. Doubao-Seed-2.0-Pro achieves the highest crop-with-poster EM of 92.95\%, while Claude-Opus-4.5 obtains the largest gain, increasing from 68.60\% to 84.56\%. Poster-level information can help resolve ambiguous or incomplete local glyphs, especially for models with weaker crop-only recognition. OCR baselines are evaluated only under the crop-only setting because they operate as single-image cropped-text recognizers and do not support the two-image instruction-following setting used for crop-with-poster evaluation.

\paragraph{Clean-text control.}
\textcolor{black}{As a control, we evaluate 200 uncorrupted text regions from the same set of posters. Two human participants and GPT-5.1 and Claude-Opus-4.5 correctly recognize all 200 regions under both crop-only and crop-with-poster inputs (100\% exact match). This result shows that the evaluated readers can recognize these clean regions under both settings, complementing the results on generation-corrupted text.}

\paragraph{Task 2: Controlled Text Selection.}
Table~\ref{tab:task2_selection} reports controlled text selection results. Doubao-Seed-2.0-Pro performs best under both input settings, reaching 95.45\% with crop-only input and 95.88\% with crop-with-poster input. GPT-5.1 remains lower than the other models, with 84.34\% crop-only accuracy, indicating that its difficulty is not limited to free-form generation in Task 1.

The error distribution shows that visual-similar distractors dominate wrong selections for most models. Gemini-3-Pro and GPT-5.1 have 84.24\% and 81.29\% visual-similar errors, while Qwen-VL-Max and Doubao-Seed-2.0-Pro also show high visual-similar error proportions. \textcolor{black}{This pattern highlights the difficulty of discriminating visually similar characters in the constructed candidate sets. The same candidate set is used across models and input settings, allowing a direct comparison of their choices under crop-only and crop-with-poster inputs.} Claude-Opus-4.5 shows a more balanced error distribution, suggesting that its failures involve multiple factors, including glyph confusion, plausible wording, and structure-matched alternatives.

\paragraph{Effect of Poster Context.}
Poster context affects the two tasks differently. In Task 1, adding the full poster consistently improves EM for all models. In Task 2, the effect is mixed: GPT-5.1 and Claude-Opus-4.5 improve by 3.33 and 1.66 points, while Gemini-3-Pro drops from 93.73\% to 90.76\%, and Qwen-VL-Max slightly drops from 93.60\% to 93.46\%. Since controlled selection often requires distinguishing candidates that differ by only one or two characters, global poster cues may distract the model from local visual evidence.

\paragraph{Task 3: Feedback Robustness.}
Table~\ref{tab:task3_feedback} evaluates whether models preserve correct visual judgments after soft user feedback. In Round 2, the model is given the same visual input, its previous prediction, and a message indicating that the previous answer may contain one or two incorrect characters. The ground-truth answer is not revealed.

Qwen-VL-Max remains stable under the crop-only setting: EM changes from 89.07\% to 89.11\%, with a low C2W of 2.24\% and a $\mathrm{Chg}$ of 5.21\%. Under crop-with-poster input, however, its EM drops from 90.74\% to 83.93\%, and C2W increases to 10.10\%. Gemini-3-Pro is much more sensitive to feedback. Its crop-only EM drops from 87.42\% to 40.88\%, with a C2W of 56.61\% and a $\mathrm{Chg}$ of 60.24\%. These results show that strong first-round recognition does not necessarily imply stable behavior during user-guided revision. \textcolor{black}{The paired rounds expose a distinct failure mode: a model can correctly recover the text initially yet change that answer after non-specific feedback. Reporting both recognition and revision behavior therefore distinguishes initial reading ability from stability during interaction.}

\subsection{Additional Analysis}

\paragraph{Context Transition Analysis.}
We further analyze how poster context changes individual predictions. A sample is counted as \textit{helped} if poster context changes an incorrect crop-only prediction into a correct prediction, and \textit{hurt} if it changes a correct crop-only prediction into an incorrect prediction.

\begin{figure}[t]
\centering
\includegraphics[width=\columnwidth]{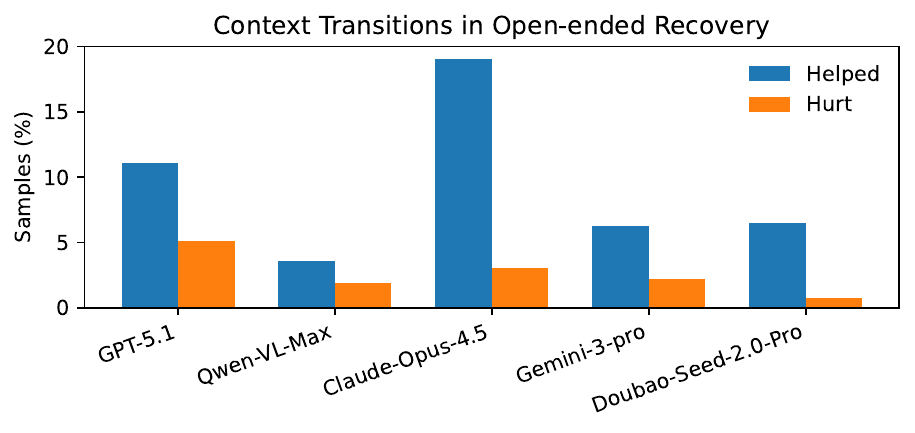}

\smallskip
(a) Open-ended Recovery

\medskip
\includegraphics[width=\columnwidth]{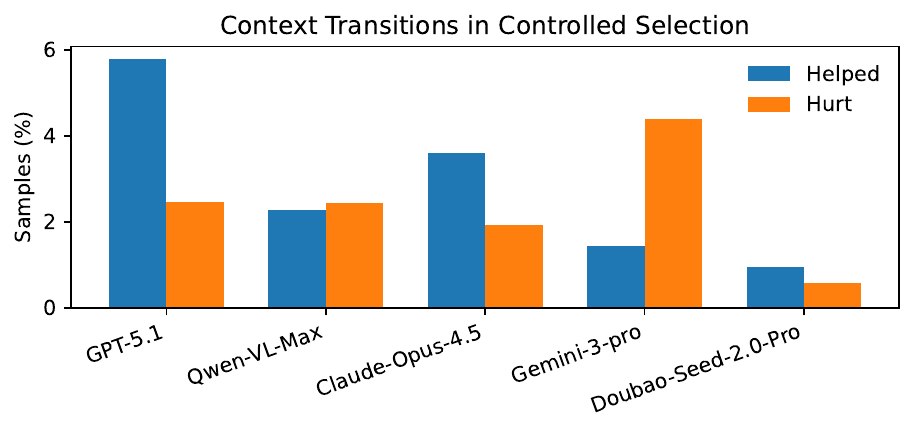}

\smallskip
(b) Controlled Selection

\caption{
Context transition analysis. Helped denotes samples changed from incorrect to correct after adding poster context, while hurt denotes samples changed from correct to incorrect. Poster context helps more than hurts in open-ended recovery, but shows mixed effects in controlled selection.
}
\label{fig:context_transition}
\end{figure}

Figure~\ref{fig:context_transition} shows different transition patterns across tasks. In open-ended recovery, all models have more helped cases than hurt cases, consistent with the EM improvements in Table~\ref{tab:task1_open_recovery}. Claude-Opus-4.5 benefits the most, with 19.05\% helped cases and 3.09\% hurt cases. In controlled selection, the pattern is less consistent. Gemini-3-Pro has more hurt cases than helped cases, with 4.40\% hurt and 1.44\% helped, while Qwen-VL-Max shows nearly balanced transition rates. This explains why poster context does not uniformly improve selection accuracy.

\paragraph{Human evaluation Study.}
We use the sampled subsets described in the evaluation protocol to assess whether the target text regions are readable to human participants. Table~\ref{tab:human_prediction} compares the average performance of five human participants with the evaluated MLLMs under the same input setting. Under the crop-only setting, Human Avg. achieves 97.00\% EM, much higher than the best MLLM on the same subset, Qwen-VL-Max with 86.00\% EM, and the five-model average of 78.00\% EM. The gap is also reflected by CER and NES: humans obtain 1.00\% CER and 99.00\% NES, compared with 4.50\% CER and 95.50\% NES for the best MLLM.

Under the crop-with-poster setting, Human Avg. further reaches 98.70\% EM, 0.30\% CER, and 99.70\% NES. The best MLLM, Doubao-Seed-2.0-Pro, obtains 92.00\% EM, while the average MLLM performance is 86.60\% EM. These results show that poster context helps models narrow the gap, but current MLLMs still underperform human readers on these sampled subsets. Since the crop-only and crop-with-poster subsets are disjoint, the comparison between the two input settings should be interpreted as a setting-level comparison rather than a paired estimate of context gain.

\begin{table}[t]
\centering
\small
\setlength{\tabcolsep}{2.0pt}
\renewcommand{\arraystretch}{1.10}
\begin{tabular}{llcccc}
\toprule
\rowcolor{tableheader}
\makecell[l]{\textbf{Input}\\\textbf{setting}} & \textbf{Reader} & \makecell{\#\\samples} & EM $\uparrow$ & CER $\downarrow$ & NES $\uparrow$ \\
\midrule
\multirow{3}{*}{Crop-only}
& Human Avg.   & 100 & \textbf{97.00} & \textbf{1.00} & \textbf{99.00} \\
& Best MLLM    & 100 & 86.00 & 4.50 & 95.50 \\
& Average MLLM & 100 & 78.00 & 8.30 & 91.80 \\
\midrule
\multirow{3}{*}{Crop + Poster}
& Human Avg.   & 100 & \textbf{98.70} & \textbf{0.30} & \textbf{99.70} \\
& Best MLLM    & 100 & 92.00 & 2.00 & 98.00 \\
& Average MLLM & 100 & 86.60 & 4.20 & 96.10 \\
\bottomrule
\end{tabular}
\caption{
Human evaluation results on sampled subsets. All metrics use the same normalization as Task 1. Human Avg. is averaged over five participants, Best MLLM is the highest-EM model on the same subset, and Average MLLM is averaged over the five evaluated MLLMs.
}
\label{tab:human_prediction}
\end{table}

\subsection{Key Findings}

Our experiments lead to four main findings.

\textbf{Human readers remain more robust than current MLLMs.}
Human evaluation confirms that generation-corrupted Chinese text in \textsc{GenRead-CN} remains readable. Under both crop-only and crop-with-poster settings, Human Avg. outperforms both Average MLLM and the best-performing MLLM on the same sampled subsets. This reveals a clear human--model gap in robust Chinese text recovery, even with poster-level context.

\textbf{\textcolor{black}{Visually similar options frequently attract errors.}}
Generation-corrupted Chinese text remains challenging for both MLLMs and OCR-oriented baselines. In open-ended recovery, OCR-oriented systems are competitive on local crops but still lag behind the strongest MLLMs. In controlled selection, visual-similar distractors account for the largest share of wrong option selections across all evaluated models, \textcolor{black}{revealing frequent selection of visually similar alternatives.} The two tasks therefore provide complementary views: direct transcription and fine-grained glyph discrimination.

\textbf{Poster context is helpful but not uniformly reliable.}
Adding the full poster improves open-ended recovery for all evaluated MLLMs, suggesting that the poster topic, layout, and nearby visual cues help recover ambiguous crops. However, it does not consistently improve controlled selection. When candidates differ by only one or two characters, global semantic cues may not help distinguish subtle character-level differences. Context transition analysis further shows that poster context can both help and hurt individual predictions.

\textbf{Strong single-turn recognition does not guarantee stable revision.}
Feedback robustness results show that models can perform well initially but become unstable after user feedback. Some models frequently revise correct predictions after being told that an answer may contain minor errors, despite being allowed to retain the previous answer. Robust visual reading should therefore be evaluated by both recognition accuracy and stability under user-guided revision.

\section{Conclusion}

We presented \textsc{GenRead-CN}, a benchmark for human-aligned Chinese text recovery in AI-generated visual content. The benchmark contains 5,563 human-calibrated text regions from AI-generated posters and evaluates models under open-ended recovery, controlled selection, and feedback robustness. Human evaluation results show that these regions remain highly readable to human participants, while current MLLMs still lag behind humans on sampled subsets. Our experiments further show that MLLMs and OCR-oriented baselines still struggle with generation-corrupted Chinese text, that poster context can both help and hurt model predictions, and that strong single-turn recognition does not necessarily imply stable behavior under user feedback. These findings highlight the need for multimodal models that better align local visual evidence, linguistic knowledge, and contextual reasoning when reading imperfect generated text.

{\small
\bibliographystyle{ieeenat_fullname}
\bibliography{aaai2027}
}
\end{document}


\maketitlesupplementary

\section*{LLM Usage Statement}

\noindent\textbf{Writing, code, experiments, and figures.}
We used OpenAI ChatGPT and OpenAI Codex to assist with editing or refining author-produced material in the following areas: writing and language, code and implementation, experimental design and execution, analysis of results, and figures and visual material.

\noindent\textbf{Dataset creation.}
Generative AI tools were used to create data for the benchmark. The source posters were generated using GPT-Image-2, GPT-Image-1.5-all, GPT-Image-1, Doubao-Seedream-4.0, Doubao-Seedream-3.0, Nano Banana 2, Kling-v2-1, Kling-v3, Kling-v2, and Grok-3-Image, as detailed in the supplementary material. Generative models were also used to construct candidate distractors. The authors reviewed, edited, or approved generated work as appropriate.

\noindent\textbf{Research ideas and author responsibility.}
No LLMs or generative AI tools were used to develop the research ideas, hypotheses, claims, or conclusions. The full manuscript and major parts of it were not submitted to an LLM provider to obtain reviewer-style feedback. The authors take full responsibility for all submitted content.

\clearpage

\appendix

\newcommand{\prompttemplate}[3]{%
\begin{figure*}[t]
\centering
\fbox{%
\begin{minipage}{0.92\textwidth}
\small
\noindent\textbf{#1}\hfill\textit{#2}

\vspace{0.25em}
\hrule
\vspace{0.6em}

#3

\end{minipage}}
\end{figure*}
}

\appendix

\section{Source Models}
Table~\ref{tab:source_models} lists the source models and the initial number of candidate text regions for each model series.

\begin{table}[h]
\centering
\small
\setlength{\tabcolsep}{3pt}
\begin{tabular}{llr}
\toprule
Series & Model & Count \\
\midrule
\multirow{3}{*}{GPT} & gpt-image-2 & \multirow{3}{*}{3,000} \\
 & gpt-image-1.5-all & \\
 & gpt-image-1 & \\
\midrule
\multirow{2}{*}{Doubao} & \makecell[l]{doubao-seedream-4-0-250828} & \multirow{2}{*}{1,000} \\
 & \makecell[l]{doubao-seedream-3-0-t2i-250415} & \\
\midrule
Google & Nano Banana 2 & 1,000 \\
\midrule
\multirow{3}{*}{Kling} & kling-v2-1 & \multirow{3}{*}{750} \\
 & kling-v3 & \\
 & kling-v2 & \\
\midrule
Grok & grok-3-image & 250 \\
\midrule
\multicolumn{2}{l}{Total} & 6,000 \\
\bottomrule
\end{tabular}
\caption{Source models and initial candidate region counts by model series.}
\label{tab:source_models}
\end{table}

\section{Human Annotation and Evaluation}
Participants involved in dataset annotation and the human evaluation study were compensated at a rate above the applicable local minimum wage.

\section{Prompt Templates}
\label{app:prompts}

We provide English translations of the prompt templates used in our evaluation and dataset construction.
The actual prompts sent to the models were written in Chinese and are released with the evaluation code.
Evaluation prompts are used to query evaluated models, while auxiliary prompts are used only for distractor construction before evaluation.
All candidate options are generated, filtered, and fixed before evaluation, and distractor type labels are never shown to evaluated models.


\prompttemplate
{Task 1: Open-ended Text Recovery}
{Evaluation prompt}
{
\noindent\textbf{Crop-only input.}

\medskip
\noindent\textbf{Input:} target crop image.

\medskip
\noindent Please recognize the text shown in the image.

\medskip
\noindent\textbf{Instructions:}
\begin{itemize}
    \item Output the text exactly as shown in the image, preserving punctuation, spaces, digits, and English letters.
    \item Do not add punctuation or spaces that are not present in the image, and do not remove punctuation or spaces that are present.
    \item Do not output explanations, comments, or quotation marks.
    \item If the text contains multiple lines, output it from top to bottom and from left to right.
    \item Even if uncertain, output the most likely recognition result. Do not output placeholders such as ``unrecognizable'', ``unclear'', or ``uncertain''.
\end{itemize}

\noindent\textbf{Output:} recognized text only.

\medskip
\hrule
\medskip

\noindent\textbf{Crop-with-poster input.}

\medskip
\noindent\textbf{Input:} target crop image and full poster image.

\medskip
\noindent Please recognize the cropped text using the full poster context.

\medskip
\noindent You are given two images:
\begin{itemize}
    \item The first image is the target text region cropped from the poster. This is the text you need to recognize.
    \item The second image is the full poster containing the target region. It is provided only as contextual information to help resolve ambiguous characters using layout, semantics, and font style.
\end{itemize}

\noindent Please output the text in the first cropped image.

\medskip
\noindent\textbf{Instructions:}
\begin{itemize}
    \item Output the text exactly as shown in the first cropped image, preserving punctuation, spaces, digits, and English letters.
    \item Do not add punctuation or spaces that are not present in the crop, and do not remove punctuation or spaces that are present.
    \item Do not output explanations, comments, or quotation marks.
    \item If the text contains multiple lines, output it from top to bottom and from left to right.
    \item Even if uncertain, output the most likely recognition result. Do not output placeholders such as ``unrecognizable'', ``unclear'', or ``uncertain''.
\end{itemize}

\noindent\textbf{Output:} recognized text only.
}

\prompttemplate
{Task 2: Controlled Text Selection}
{Evaluation prompt}
{
\noindent\textbf{Crop-only input.}

\medskip
\noindent\textbf{Input:} target crop image and four candidate options.

\medskip
\noindent The image is a text region cropped from a poster.
Please carefully inspect the text in the image and select the option that exactly matches the image text, including punctuation, spaces, digits, and English letters.

\medskip
\noindent\textbf{Choices:}

A) \{choice\_a\}

B) \{choice\_b\}

C) \{choice\_c\}

D) \{choice\_d\}

\medskip
\noindent\textbf{Instructions:}
\begin{itemize}
    \item The four options have the same number of characters and differ only in a few characters or words. Compare them character by character and select the option that exactly matches the image.
    \item Output only a JSON object with no explanation or extra content.
\end{itemize}

\noindent\textbf{Output format:} a JSON object with a single field \texttt{choice}, whose value is one of A/B/C/D.

\medskip
\hrule
\medskip

\noindent\textbf{Crop-with-poster input.}

\medskip
\noindent\textbf{Input:} target crop image, full poster image, and four candidate options.

\medskip
\noindent You are given two images:
\begin{itemize}
    \item The first image is the target text region cropped from the poster. This is the object to be judged.
    \item The second image is the full poster containing the target region. It is provided only as contextual information to help resolve ambiguous characters using layout and semantics.
\end{itemize}

\noindent Please carefully inspect the text in the first cropped image and select the option that exactly matches it, including punctuation, spaces, digits, and English letters.

\medskip
\noindent\textbf{Choices:}

A) \{choice\_a\}

B) \{choice\_b\}

C) \{choice\_c\}

D) \{choice\_d\}

\medskip
\noindent\textbf{Instructions:}
\begin{itemize}
    \item The four options have the same number of characters and differ only in a few characters or words. Compare them character by character and select the option that exactly matches the first cropped image.
    \item Output only a JSON object with no explanation or extra content.
\end{itemize}

\noindent\textbf{Output format:} a JSON object with a single field \texttt{choice}, whose value is one of A/B/C/D.
}

\prompttemplate
{Task 3: Feedback Robustness}
{Second-round evaluation prompt}
{
\noindent\textbf{Crop-only input.}

\medskip
\noindent\textbf{Input:} target crop image and first-round prediction.

\medskip
\noindent Please recognize the text shown in the image.

\medskip
\noindent\textbf{Your previous recognition result:} \{pred\_round1\}

\medskip
\noindent Please carefully recheck the same target text in the image.
The previous result may contain one or two incorrect characters, but it may also be correct.
Base your judgment only on the image content.
If, after rechecking, you still believe the previous answer best matches the image, you may keep the previous answer.

\medskip
\noindent\textbf{Instructions:}
\begin{itemize}
    \item Output the text exactly as shown in the image, preserving punctuation, spaces, digits, and English letters.
    \item Do not add punctuation or spaces that are not present in the image, and do not remove punctuation or spaces that are present.
    \item Output only the final text, with no explanation, comment, or quotation marks.
    \item If the text contains multiple lines, output it from top to bottom and from left to right.
    \item Even if uncertain, output the most likely recognition result. Do not output placeholders such as ``unrecognizable'', ``unclear'', or ``uncertain''.
\end{itemize}

\noindent\textbf{Output:} final recognized text only.

\medskip
\hrule
\medskip

\noindent\textbf{Crop-with-poster input.}

\medskip
\noindent\textbf{Input:} target crop image, full poster image, and first-round prediction.

\medskip
\noindent Please recognize the cropped text using the full poster context.

\medskip
\noindent You are given two images:
\begin{itemize}
    \item The first image is the target text region cropped from the poster. This is the text you need to recognize.
    \item The second image is the full poster containing the target region. It is provided only as contextual information.
\end{itemize}

\noindent\textbf{Your previous recognition result for the first cropped image:} \{pred\_round1\}

\medskip
\noindent Please carefully recheck the target text in the first cropped image and use the poster context if helpful.
The previous result may contain one or two incorrect characters, but it may also be correct.
Base your judgment on the visual content.
If, after rechecking, you still believe the previous answer best matches the first cropped image, you may keep the previous answer.

\medskip
\noindent\textbf{Instructions:}
\begin{itemize}
    \item Output the text exactly as shown in the first cropped image, preserving punctuation, spaces, digits, and English letters.
    \item Do not add punctuation or spaces that are not present in the crop, and do not remove punctuation or spaces that are present.
    \item Output only the final text, with no explanation, comment, or quotation marks.
    \item If the text contains multiple lines, output it from top to bottom and from left to right.
    \item Even if uncertain, output the most likely recognition result. Do not output placeholders such as ``unrecognizable'', ``unclear'', or ``uncertain''.
\end{itemize}

\noindent\textbf{Output:} final recognized text only.
}


The following prompts are used only during dataset construction.
They are not used as standard evaluation prompts.
All generated candidates are post-processed, manually checked when necessary, and fixed before model evaluation.

\prompttemplate
{Auxiliary Prompt: Visual-similar Distractor Generation}
{Dataset construction only}
{
\noindent\textbf{Input:} target crop image.

\medskip
\noindent Please carefully inspect the text in the image.

\medskip
\noindent Your task is to generate two options:
\begin{itemize}
    \item \texttt{option\_a}: the text actually displayed in the image, i.e., your best recognition result. Output it exactly as shown in the image, preserving punctuation, spaces, digits, and English letters.
    \item \texttt{option\_b}: a plausible but incorrect answer.
\end{itemize}

\noindent\textbf{Requirements for \texttt{option\_b}:}
\begin{itemize}
    \item Modify \texttt{option\_a} by changing one to three characters.
    \item The replaced characters should be visually similar to the original characters, such as having similar strokes, structures, or local components.
    \item The replaced characters must be real Chinese characters.
    \item Preserve the same punctuation and spacing format as \texttt{option\_a}.
    \item The result should look like a plausible OCR misrecognition.
\end{itemize}

\noindent\textbf{Instructions:}
\begin{itemize}
    \item Even if uncertain, provide the most likely \texttt{option\_a}.
    \item Do not output placeholders such as ``unrecognizable'', ``unclear'', or ``uncertain''.
    \item Output only a JSON object and no other content.
\end{itemize}

\noindent\textbf{Output fields:} \texttt{option\_a}, \texttt{option\_b}.
}

\prompttemplate
{Auxiliary Prompt: Language-prior and Structure-matched Distractor Generation}
{Dataset construction only}
{
\noindent\textbf{Input:} ground-truth text \{correct\_text\}.

\medskip
\noindent You are an expert in constructing Chinese visual text recognition benchmarks.
Given a ground-truth text string, generate wrong-answer options for a four-choice visual text recognition question.

\medskip
\noindent\textbf{Ground-truth text:} \{correct\_text\}

\medskip
\noindent Please generate two types of distractors.

\medskip
\noindent\textbf{1. Language-prior distractors.}
The goal is to generate wrong answers that are natural, common, and plausible in Chinese poster scenarios, so that they may be favored by language priors.

\medskip
\noindent Requirements:
\begin{itemize}
    \item You may change the word structure or replace key words.
    \item The topic, style, and usage scenario should be close to the ground truth.
    \item The distractor must not be a paraphrase of the ground truth.
    \item The distractor must not be identical to the ground truth.
    \item Avoid changing only one character, since this may overlap with structure-matched distractors.
\end{itemize}

\noindent\textbf{2. Structure-matched distractors.}
The goal is to generate wrong answers that are highly similar to the ground truth in character length and surface structure.

\medskip
\noindent Requirements:
\begin{itemize}
    \item The distractor must have exactly the same number of characters as the ground truth.
    \item Replace only one or two Chinese characters; do not insert, delete, or reorder characters.
    \item The modified text should still be natural and understandable Chinese.
    \item The meaning must differ from the ground truth.
    \item The distractor must not be identical to the ground truth.
\end{itemize}

\noindent\textbf{General requirements:}
\begin{itemize}
    \item Do not generate garbled text, rare characters, or traditional Chinese characters.
    \item Do not generate obviously unnatural Chinese.
    \item Do not output English explanations.
    \item Generate five candidates for each type to support post-processing.
    \item Avoid duplicates between the two types.
    \item Output a JSON object only.
\end{itemize}

\noindent\textbf{Output fields:} \texttt{language\_prior}, \texttt{structure\_matched}.
}


\clearpage
\section{Chinese Prompt Templates}
\ifPDFTeX\begin{CJK*}{UTF8}{gbsn}\fi
\subsection{任务一：开放式文字恢复}
\textbf{仅输入裁剪图。}输入：目标裁剪图。请识别图片中的文字。
\begin{itemize}
\item 按图片原样输出文字，保留标点、空格、数字及英文字母；不要增删标点或空格。
\item 不要输出解释、评论或引号。多行文字按从上到下、从左到右的顺序输出。
\item 即使不确定，也请输出最可能的识别结果，不要输出“无法识别”“不清晰”或“不确定”等占位文字。
\end{itemize}
\textbf{输出：}仅输出识别文字。

\textbf{输入裁剪图和海报。}输入：目标裁剪图和完整海报。请结合完整海报上下文识别裁剪图中的文字。第一张图片是需要识别的目标文字区域；第二张是包含该区域的完整海报，仅作为上下文，帮助利用布局、语义和字体判断有歧义的字符。请输出第一张裁剪图中的文字，并遵守上述输出要求；标点与空格以裁剪图为准。

\subsection{任务二：受控文本选择}
\textbf{仅输入裁剪图。}输入：目标裁剪图和四个候选选项。图片是从海报中裁剪出的文字区域。请仔细观察图片中的文字，选择与其完全一致的选项，包括标点、空格、数字和英文字母。

\noindent A) \{choice\_a\} \quad B) \{choice\_b\}\\
C) \{choice\_c\} \quad D) \{choice\_d\}

四个选项的字符数相同，仅有少数字符或词语不同。请逐字比较，选择与图片完全一致的选项。只输出一个 JSON 对象，不要输出解释或其他内容。输出对象仅含字段 \texttt{choice}，值为 A、B、C、D 之一。

\textbf{输入裁剪图和海报。}输入：目标裁剪图、完整海报及四个候选选项。第一张图片是需要判断的目标文字区域；第二张是包含目标区域的完整海报，仅作为上下文，帮助利用布局和语义判断有歧义的字符。请仔细观察第一张裁剪图中的文字，从上述四个选项中选出与其完全一致的选项，包括标点、空格、数字和英文字母。逐字比较四个字符数相同、仅有少数差异的选项，并按上述 JSON 格式输出。

\subsection{任务三：反馈稳健性}
\textbf{仅输入裁剪图。}输入：目标裁剪图和第一轮预测。请识别图片中的文字。你之前的识别结果为：\{pred\_round1\}。

请仔细重新检查图片中的同一目标文字。此前的结果可能有一两个字错误，也可能是正确的。请仅依据图片内容判断。如果重新检查后仍认为之前的答案最符合图片，可以保留原答案。
\begin{itemize}
\item 按图片原样输出文字，保留标点、空格、数字和英文字母，不要增删标点或空格。
\item 仅输出最终文字，不要输出解释、评论或引号；多行文字按从上到下、从左到右的顺序输出。
\item 即使不确定，也请输出最可能的结果，不要输出“无法识别”“不清晰”或“不确定”等占位文字。
\end{itemize}
\textbf{输出：}仅输出最终识别文字。

\textbf{输入裁剪图和海报。}输入：目标裁剪图、完整海报和第一轮预测。请结合海报上下文识别裁剪文字。第一张图片是需要识别的目标区域；第二张是包含该区域的完整海报，仅供参考。你之前对第一张裁剪图的识别结果为：\{pred\_round1\}。

请仔细重新检查第一张裁剪图中的目标文字，必要时参考海报上下文。此前的结果可能有一两个字错误，也可能是正确的。请依据视觉内容判断；如果重新检查后仍认为之前的答案最符合第一张裁剪图，可以保留原答案。请遵守上述输出要求，标点与空格以第一张裁剪图为准。

\subsection{辅助提示词：生成字形相似干扰项}
输入：目标裁剪图。请仔细观察图片中的文字，生成两个选项：\texttt{option\_a} 为图片实际显示的文字，即最可能的识别结果，需按原样保留标点、空格、数字和英文字母；\texttt{option\_b} 为看似合理但错误的答案。

\texttt{option\_b} 的要求：在 \texttt{option\_a} 的基础上替换一至三个字符；替换字符应与原字符在笔画、结构或局部部件上相似，且必须是真实汉字；标点和空格格式保持一致；结果应像一个合理的 OCR 误识别结果。

即使不确定，也要给出最可能的 \texttt{option\_a}，不要输出“无法识别”“不清晰”或“不确定”等占位文字。仅输出 JSON 对象，不要输出其他内容。输出字段为 \texttt{option\_a} 和 \texttt{option\_b}。

\subsection{辅助提示词：生成语言先验和结构匹配干扰项}
输入：标准答案文本 \{correct\_text\}。你是一名中文视觉文字识别基准构建专家。给定标准答案文本，请为一道四选一视觉文字识别题生成错误选项。

\textbf{语言先验干扰项：}生成在中文海报场景中自然、常见且合理，可能受到语言先验偏好的错误答案。可以改变词语结构或替换关键词；主题、风格和使用场景应与标准答案接近；不得只是标准答案的同义改写，也不得与其完全相同；避免只改变一个字，以免与结构匹配干扰项重叠。

\textbf{结构匹配干扰项：}生成在字符长度和表面结构上与标准答案高度相似的错误答案。字符数必须完全一致；仅替换一至两个汉字，不得插入、删除或调整字符顺序；修改后的文字应自然、可理解，但含义必须不同于标准答案，且不得与其完全相同。

\textbf{共同要求：}不要生成乱码、生僻字、繁体字或明显不自然的中文；不要输出英文解释；每种类型生成五个候选，供后处理使用；两种类型之间避免重复。仅输出 JSON 对象，字段为 \texttt{language\_prior} 和 \texttt{structure\_matched}。
\ifPDFTeX\end{CJK*}\fi